\documentclass[10pt,twocolumn,letterpaper]{article}

\usepackage[pagenumbers]{cvpr}
\usepackage[T1]{fontenc}
\usepackage{graphicx}
\usepackage{microtype}
\usepackage{amsmath,amssymb}
\usepackage{booktabs,tabularx}
\usepackage{enumitem}
\usepackage{placeins,balance}
\usepackage{algorithm,algpseudocode}

\setlist{nosep,leftmargin=*}
\definecolor{cvprblue}{rgb}{0.21,0.49,0.74}
\usepackage[breaklinks,colorlinks,allcolors=cvprblue]{hyperref}

\hypersetup{
  pdftitle={Embodied Task Topology: Discovering Task Relationships from Embodied Motion},
  pdfauthor={Zonghao Guo, Peng Yang, Yunkai Guo, Zhaoyang Li, Chengxin Xu, Wanting Li, Wanjin Feng},
  pdfdisplaydoctitle=true
}

\newcommand{\ETT}{\textup{\textsc{ETT}}}

\newcommand{\KL}{\mathrm{KL}}

\title{Embodied Task Topology: Discovering Task Relationships from Embodied Motion}

\author{%
  Zonghao Guo\textsuperscript{1,2}\qquad Peng Yang\textsuperscript{1,2}\qquad Yunkai Guo\textsuperscript{1,2}\qquad Zhaoyang Li\textsuperscript{1,2}\\[1pt]
  Chengxin Xu\textsuperscript{4}\qquad Wanting Li\textsuperscript{1,*}\qquad Wanjin Feng\textsuperscript{3,*}\\[3pt]
  \normalsize\textsuperscript{1}Institute of Automation, Chinese Academy of Sciences\\[-1pt]
  \normalsize\textsuperscript{2}School of Artificial Intelligence, University of Chinese Academy of Sciences\\[-1pt]
  \normalsize\textsuperscript{3}Tsinghua University\qquad \normalsize\textsuperscript{4}Beijing Institute of Technology\\[1pt]
  \small\textsuperscript{*}Corresponding authors.
}

\begin{document}
\maketitle

\begin{abstract}
Understanding relationships among robotic manipulation tasks is essential for organizing embodied
experience and facilitating cross-task knowledge reuse. However, task relationships cannot be fully
characterized by semantic objectives or isolated motion patterns, as different tasks may share local
behaviors while exhibiting distinct temporal organizations. We propose \textbf{Embodied Task Topology
(\ETT{})}, a framework that discovers task relationships directly from multimodal demonstrations.
\ETT{} integrates robot proprioception and wrist-camera optical flow to identify shared motion
states across tasks, and introduces a duration-weighted transition signature to characterize their
temporal organization. Jensen--Shannon divergence is then used to construct a task dissimilarity
matrix and hierarchical topology. Topology construction requires neither policy training nor
transfer-performance measurements.
Experiments on controlled skill compositions and RoboTwin tasks evaluate ETT's structural validity, alignment with multi-policy capabilities, source-policy selection, and motion-state interpretability.
In a six-task RoboTwin transfer pool, ETT-selected source policies achieve an average success rate of 54.2\%, compared with 22.1\% for uniform random selection.
These results demonstrate that ETT provides an effective framework for discovering task relationships from embodied motion, organizing robotic experience, and facilitating cross-task policy reuse.

\end{abstract}

\section{Introduction}
\label{sec:intro}

Understanding relationships among manipulation tasks is essential for organizing robotic
experience and reusing learned capabilities. Robot datasets increasingly span diverse tasks,
environments, and embodiments~\cite{openx2023,khazatsky2024droid}, while generalist policies learn
from these collections to support a broad repertoire of behaviors~\cite{ghosh2024octo,kim2024openvla,pi2025pi05}.
As experience accumulates, the task collection itself becomes an object of study: which tasks
share execution structure, how should their demonstrations be organized, and which existing
policies should be retrieved for a target task? A computational description of task relationships
provides a basis for connecting demonstrations, skills, and policies across a growing task library.

Computer vision has established the practical value of studying task relationships. Taskonomy
constructs a computational taxonomy from measured transfer dependencies~\cite{zamir2018taskonomy}.
RSA and Task2Vec describe tasks through model-response similarity and Fisher-information
embeddings, respectively~\cite{Dwivedi_2019_CVPR,achille2019task2vec}, while Task2Box represents
asymmetric relationships through box embeddings~\cite{Daroya_2024_CVPR}. These approaches make
task relationships explicit and useful for model selection. For robotic manipulation, the
corresponding question is how to derive comparable task descriptions from the physical processes
recorded in demonstrations.

Extending task relationship modeling to manipulation requires accounting for physical execution.
Visual tasks such as depth estimation and semantic segmentation are defined by different
prediction objectives. Manipulation tasks can share the same robot, sensor inputs, and action
space while differing in how motion is organized to interact with objects. Affinities between
visual prediction models therefore cannot be directly equated with relationships between
embodied tasks: they do not explicitly describe robot motion, gripper changes, or the temporal
structure of interaction. Demonstrations of stacking two and three bowls contain recurring pick-and-place
behavior, whereas bottle shaking exhibits repeated oscillatory motion. Picking up and shaking
a bottle may involve the same object category, yet differ in which local
motion states follow one another. Shared fragments and
their local transitions offer a way to relate these executions. Skill-discovery methods have
established reusable behavioral units and their compositions in unsegmented
demonstrations~\cite{niekum2015grounded,kipf2019compile,Zhu_2022_RAL}, and flow-based retrieval
has demonstrated the usefulness of motion similarity for reusing cross-task
data~\cite{lin2024flowretrieval}. These findings motivate studying execution structure at the
level of entire tasks and their demonstration collections.

Building such a representation requires connecting local motion with task-level organization.
Motion fragments from different tasks need a shared vocabulary, while multiple demonstrations
must be aggregated despite differences in their lengths and state durations. Proprioception
records end-effector and gripper motion, and wrist-camera optical flow contributes visual-motion
evidence from interaction. A shared state space makes fragments comparable across demonstrations;
transitions between adjacent segments and their durations then summarize how these fragments
are locally organized within each task.

We propose \textbf{\ETT{} (Embodied Task Topology)}, a framework that constructs task relationships from
proprioceptive and visual motion. A shared Gaussian HMM~\cite{rabiner1989hmm} discovers local motion states across
demonstrations. For each task, \ETT{} pools transitions between adjacent state segments, weights
them by destination-segment duration, and normalizes the result into a task signature.
Jensen--Shannon divergence between signatures defines task dissimilarity, supporting hierarchical
organization and nearest-source policy retrieval. Topology construction uses demonstrations
without requiring candidate-policy training or cross-task transfer measurements. We evaluate
the resulting relationships through controlled motion compositions, independent multi-policy
capability profiles, executed zero-shot policy transfer in RoboTwin, and motion-state
interpretation.

Our main contributions are summarized as follows:
\begin{itemize}
    \item We introduce \textbf{Embodied Task Topology (ETT)}, a demonstration-driven framework that discovers and organizes relationships among robotic manipulation tasks from multimodal embodied motion, without requiring policy training or transfer-performance measurements.

    \item We propose a \textbf{duration-weighted transition signature} in a shared motion-state space, capturing how local motion states connect and contribute to the temporal organization of manipulation tasks.

    \item We reveal an empirical connection between embodied motion structure and cross-task policy generalization: tasks with related execution structures exhibit stronger agreement in independently measured policy capabilities, and their structural proximity provides an effective signal for zero-shot source-policy selection. In a six-task transfer study, topology-guided selection achieves 54.2\% average success, compared with 22.1\% for random selection.
\end{itemize}

\section{Related Work}
\label{sec:related}

\subsection{Task Relationship Modeling}

Taskonomy organizes visual tasks using transfer dependencies~\cite{zamir2018taskonomy}.
RSA compares pretrained-model responses~\cite{Dwivedi_2019_CVPR}, and Task2Vec uses
probe-network Fisher information to embed classification tasks~\cite{achille2019task2vec}.
DEPARA represents pretrained knowledge through attribution graphs for model and layer
selection~\cite{Song_2020_CVPR}; Task2Box uses overlapping boxes to model asymmetric
task relationships~\cite{Daroya_2024_CVPR}. These approaches establish several forms of
task representation and relationship geometry.

Transferability metrics provide complementary tools for model selection. LEEP uses source-model
predictions on target data~\cite{nguyen2020leep}, LogME evaluates label evidence conditioned on
pretrained features~\cite{you2021logme}, and OTCE combines domain and task
differences~\cite{tan2021otce}. OTDD defines a model-agnostic dataset distance using optimal
transport~\cite{alvarezmelis2020otdd}. Relationships can also guide learning and transfer: cross-task
consistency constrains inference paths~\cite{Zamir_2020_CVPR}, Taskology coordinates related
tasks through consistency losses~\cite{Lu_2021_CVPR}, Zero-Shot Task Transfer generates novel-task
models from known-task parameters and correlations~\cite{Pal_2019_CVPR}, and AT/DT transfers
task mappings across domains~\cite{Ramirez_2019_ICCV}. ETAP uses task affinity and
measured gains from a sample of task groups to predict which tasks benefit from joint
training~\cite{ayman2026etap}.
Relationships among manipulation tasks also depend on robot motion, gripper behavior,
and how interactions unfold over time. \ETT{} represents this execution structure
through shared motion states and their transitions in demonstrations.

\subsection{Skill Discovery}

Niekum et al. discover repeated behavior in demonstrations and organize grounded skills into
finite-state task representations~\cite{niekum2015grounded}. CompILE learns variable-length
behavioral segments and latent codes for recomposition~\cite{kipf2019compile}. BUDS discovers
recurring skills from hierarchical demonstration structure~\cite{Zhu_2022_RAL}, LOTUS extends
skill discovery to continual imitation learning~\cite{wan2024lotus}, and QueST learns quantized
temporal action abstractions~\cite{mete2024quest}. AnyBimanual composes skills from
a unimanual policy for bimanual manipulation~\cite{lu2025anybimanual}. Visual pretraining provides another shared
representation: R3M learns from human videos for downstream manipulation~\cite{nair2022r3m},
and VC-1 studies pretrained visual representations across embodied tasks~\cite{majumdar2023vc1}.
\ETT{} aggregates motion-state transitions across demonstrations into task-level distributions,
making entire tasks the units of comparison and organization.

\begin{figure*}[t]
    \centering
    \includegraphics[width=\textwidth]{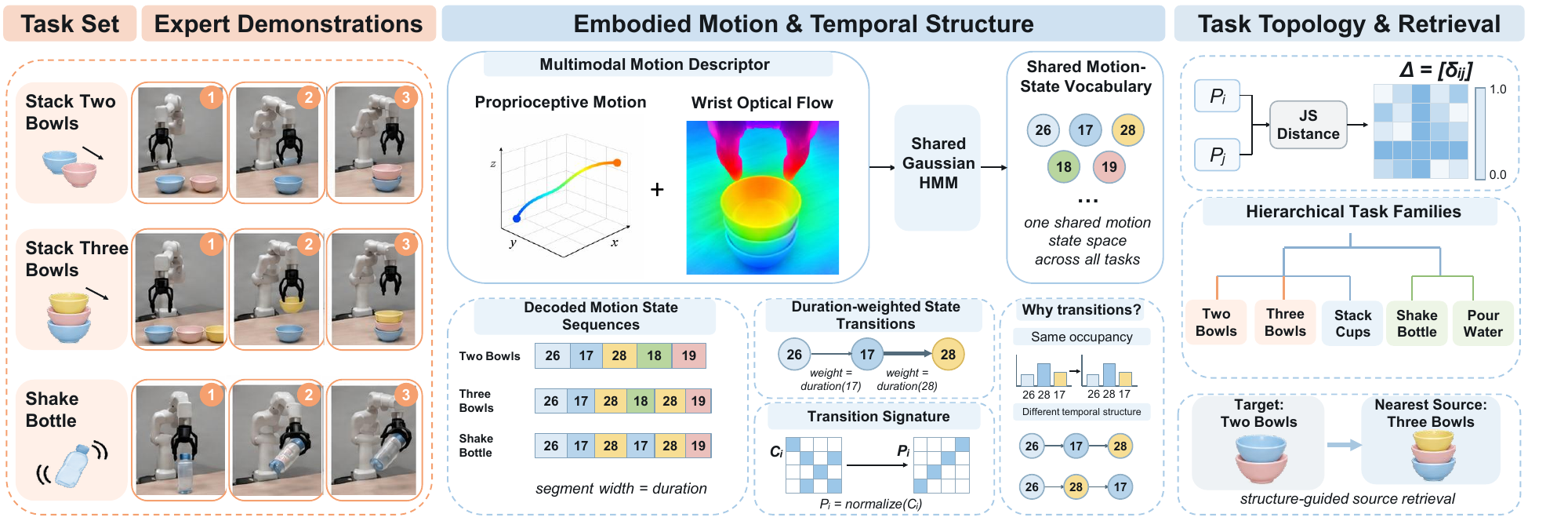}
    \caption{Schematic overview of ETT. Proprioception and wrist optical flow
    feed a shared motion-state model. Duration-weighted transitions form task
    signatures for hierarchical clustering and nearest-source retrieval.}
    \label{fig:ett_overview}
\end{figure*}

\subsection{Multi-Task Data}

BridgeData V2 and DROID collect diverse manipulation demonstrations~\cite{walke2023bridgedatav2,khazatsky2024droid},
while Open X-Embodiment pools data across robot embodiments~\cite{openx2023}. LIBERO studies
knowledge transfer across lifelong-learning task suites~\cite{liu2023libero}, and RoboTwin 2.0
supports scalable bimanual data generation and randomized evaluation~\cite{chen2025robotwin}.
At the policy level, RT-1 learns scalable multi-task control~\cite{brohan2022rt1}, RT-2 transfers
vision-language knowledge to actions~\cite{brohan2023rt2}, and Octo, OpenVLA, and $\pi_{0.5}$
advance generalist manipulation and adaptation~\cite{ghosh2024octo,kim2024openvla,pi2025pi05}.
Task topology addresses the organization of this growing experience: it relates tasks and
provides a structure for querying existing demonstrations and policies.

\subsection{Demonstration Retrieval}

Behavior Retrieval queries useful transitions from offline data for target-policy
learning~\cite{du2023behavior}. STRAP retrieves relevant sub-trajectories using visual
representations and dynamic time warping~\cite{memmel2025strap}, while FlowRetrieval uses
optical-flow-based motion similarity to retrieve data and guide few-shot
learning~\cite{lin2024flowretrieval}. Im2Flow2Act uses object motion to transfer
manipulation behaviors from human videos and simulation to physical robots~\cite{xu2025im2flow2act}.
In policy-library retrieval, SRSA learns to predict zero-shot transfer
success from geometry, dynamics, and expert-action features, then retrieves and adapts assembly
policies~\cite{srsa2025}. SRSA trains its predictor on measured cross-task
transfer outcomes. \ETT{} constructs task signatures and a hierarchy from shared
motion-state transitions. Its retrieval rule uses demonstration-derived task dissimilarity;
policy-execution outcomes evaluate the resulting source choices.

\section{Problem Formulation}
\label{sec:problem}

We consider a collection of robotic manipulation tasks
$\mathcal{T}=\{T_1,\ldots,T_N\}$. Throughout the paper, $i$ and $j$ index tasks,
$e$ indexes a demonstration of a task, and $t$ indexes a frame within that demonstration.
Task $T_i$ has $E_i$ demonstrations, collected in
$\mathcal{D}_i=\{\tau_{i,e}\}_{e=1}^{E_i}$.
Each demonstration is a time-ordered sequence of synchronized observations:
\begin{equation}
\tau_{i,e}
=
\left\{
(\mathbf{r}_{i,e,t},\mathbf{I}_{i,e,t})
\right\}_{t=1}^{L_{i,e}},
\end{equation}
where $\mathbf{r}_{i,e,t}$ is the robot's proprioceptive observation and
$\mathbf{I}_{i,e,t}$ contains the wrist-camera images at the same frame.
$L_{i,e}$ is the number of frames in demonstration $e$ of task $i$.

Our goal is to summarize the demonstrations of each task into one motion-structure signature
$\mathbf{P}_i$, then compare pairs of signatures using a dissimilarity score $D_{ij}$.
A smaller $D_{ij}$ means that tasks $T_i$ and $T_j$ have more similar demonstrated motion
structure. These pairwise scores support task organization and source-policy selection.
Both the signatures and their dissimilarities are constructed from demonstrations without
using policy-performance measurements.

\section{ETT: Embodied Task Topology}
\label{sec:method}

\subsection{Overall Framework}

As illustrated in Fig.~\ref{fig:ett_overview}, \ETT{} consists of four stages. First, proprioceptive
measurements and wrist-camera optical flow are integrated into a frame-level motion representation.
Second, a shared Gaussian HMM discovers common local motion states across demonstrations. Third, the
decoded state sequences are summarized into duration-weighted transition signatures. Finally,
pairwise Jensen--Shannon divergence and hierarchical clustering establish the task topology. The
central idea is to characterize each task through the temporal relationships among shared motion
states, rather than isolated motion features or state frequencies.

\subsection{Multimodal Motion Representation and Shared State Discovery}

\paragraph{Multimodal motion representation.}
Robot proprioception describes the robot's internal motion, while wrist-camera optical flow provides
complementary information about visual motion during physical interaction. We combine these
modalities into one motion descriptor for each frame:
\begin{equation}
\mathbf{x}_{i,e,t}
=
\left[
\phi_{\mathrm{prop}}(\mathbf{r}_{i,e,t});
\phi_{\mathrm{flow}}(\mathbf{I}_{i,e,t})
\right],
\label{eq:feature}
\end{equation}
where $\phi_{\mathrm{prop}}$ extracts end-effector motion and gripper changes, and
$\phi_{\mathrm{flow}}$ summarizes wrist-camera optical flow. The semicolon denotes concatenation:
the two feature groups describe the same frame. We standardize each feature using statistics
estimated from the demonstrations used to fit the shared model.

\paragraph{Shared motion state discovery.}
We fit one Gaussian HMM with $K$ states to the motion descriptors from all demonstrations.
Each state describes a recurring local motion pattern through a Gaussian distribution over
descriptors, and the same state vocabulary is used for every task.
For each demonstration, we use the Viterbi algorithm~\cite{rabiner1989hmm} to find the most
likely sequence of states under this fitted model. In practical terms, it assigns a state to
each frame while jointly accounting for the observed motion and transitions between states.
Each demonstration is decoded separately, so no state transition crosses an episode boundary.

\begin{algorithm}[t]
\caption{Constructing Embodied Task Topology}
\label{alg:ett}
\begin{algorithmic}[1]
\Require Demonstrations $\{\mathcal{D}_t\}_{t=1}^{T}$;
feature map $\phi$; number of states $K$;
cut threshold $\theta$; minimum segment length $\ell_{\min}$
\Ensure Task distances $\Delta\in\mathbb{R}^{T\times T}$;
task families $\{G_k\}$

\For{each episode $e$ of each task $t$}
    \For{each frame $f$}
        \State $x_{e,f}\gets\phi(o_{e,f})\in\mathbb{R}^{d}$
    \EndFor
\EndFor

\State Standardize features over pooled frames
\State Fit a shared diagonal-covariance Gaussian HMM
using all episodes and their sequence lengths

\For{each episode $e$}
    \State $s_e\gets\mathrm{Viterbi}(x_e)$
    \State Segment consecutive identical states
    \State Merge segments shorter than $\ell_{\min}$
    into a neighboring segment
    \State Coalesce adjacent segments with identical states
\EndFor

\For{each task $t$}
    \State $C_t\in\mathbb{R}^{K\times K}\gets 0$
    \For{each episode $e$ of task $t$}
        \For{$j=2,\dots,J_e$}
            \State Let $\tau_{e,j}$ denote the duration
            of segment $j$
            \State $C_t(s_{e,j-1},s_{e,j})
            \mathrel{+}=\tau_{e,j}$
        \EndFor
    \EndFor
    \State $P_t\gets C_t/\sum_{a,b}C_t(a,b)$
\EndFor

\For{each task pair $(i,j)$}
    \State $\delta_{ij}\gets
    \mathrm{JS}(P_i,P_j)/\log 2$
\EndFor

\State $\Delta\gets[\delta_{ij}]$
\State $\{G_k\}\gets
\mathrm{CompleteLinkage}(\Delta,\theta)$
\State \Return $\Delta,\{G_k\}$
\end{algorithmic}
\end{algorithm}

\subsection{Temporal Transition-based Task Representation}

State occupancy alone cannot distinguish tasks that contain similar local motion patterns but
organize them differently over time. We therefore represent each task through transitions between
adjacent motion-state segments, weighted by the duration of the destination segment.

We group consecutive frames with the same decoded state into segments, merge short segments,
and coalesce any adjacent segments with the same state. For demonstration $e$ of task $i$, write
\begin{equation}
\mathcal{R}_{i,e}
=
\big((s_{i,e,\ell},d_{i,e,\ell})\big)_{\ell=1}^{J_{i,e}}
\end{equation}
for the resulting ordered sequence of segments. Here $\ell$ indexes segments,
$J_{i,e}$ is their number, $s_{i,e,\ell}$ is a segment's state label, and
$d_{i,e,\ell}$ is its duration in frames.

For every transition from state $a$ to state $b$, we add the duration of the destination
segment to entry $C_i(a,b)$. Pooling these contributions across the demonstrations of task $i$
gives the task's transition matrix:
\begin{equation}
\begin{aligned}
    C_i(a,b)
    ={} \sum_{e=1}^{E_i}\sum_{\ell=2}^{J_{i,e}}d_{i,e,\ell}  {}\cdot\mathbf{1}[s_{i,e,\ell-1}=a]\,
                \mathbf{1}[s_{i,e,\ell}=b].
\end{aligned}
\label{eq:transition}
\end{equation}
The indicator terms select transitions with the state labels $a$ and $b$.
A longer destination segment contributes more weight to its incoming transition.
Only within-demonstration transitions are counted, and coalescing equal-state neighbors
leaves no self-transitions.

Because tasks may differ in demonstration count and episode length, we divide each entry
by the total transition weight across all state pairs:
\begin{equation}
P_i(a,b)
=
\frac{C_i(a,b)}
{\sum_{a'=1}^{K}\sum_{b'=1}^{K}C_i(a',b')}.
\label{eq:signature}
\end{equation}
The resulting $\mathbf{P}_i$ is the task signature: $P_i(a,b)$ is the proportion of total
transition weight assigned to $a\!\rightarrow\!b$. Normalization is global across the matrix,
so the signature jointly describes which states connect and their relative temporal contributions.

\subsection{Task Topology Construction and Source Task Selection}

\paragraph{Task dissimilarity.}
We compare two normalized task signatures using Jensen--Shannon divergence:
\begin{equation}
\begin{aligned}
    D_{ij}
    &={} \frac{1}{2\log 2}\Big[\KL(\mathbf{P}_i\Vert\mathbf{M}_{ij}) {}+\KL(\mathbf{P}_j\Vert\mathbf{M}_{ij})\Big], \\
    \mathbf{M}_{ij}
    & ={}\frac{\mathbf{P}_i+\mathbf{P}_j}{2}.
\end{aligned}
\label{eq:js}
\end{equation}
The transition matrices are treated as distributions over $K^2$ entries. The normalized divergence
lies in $[0,1]$, with smaller values indicating greater structural similarity.

\paragraph{Task topology and source selection.}
We compute all pairwise dissimilarities to form
$\mathbf{D}=[D_{ij}]_{N\times N}$ and apply agglomerative hierarchical clustering with complete linkage to obtain task groups at a selected threshold. The resulting dissimilarity matrix and hierarchy jointly describe the relationships among manipulation tasks.

For a target task $T_i$, let $\mathcal{S}_i$ contain the indices of its candidate source tasks.
We select the source with the smallest task dissimilarity:
\begin{equation}
j^*(i)=\arg\min_{j\in\mathcal{S}_i}D_{ij}.
\label{eq:source}
\end{equation}
This selection uses demonstration-derived task signatures without training or evaluating candidate
policies. Since Jensen--Shannon divergence is symmetric, \ETT{} measures structural similarity
rather than directional transferability; the relationship between structural proximity and actual
policy transfer is evaluated separately. Algorithm~\ref{alg:ett} summarizes the topology construction.

\section{Experiments}
\label{sec:experiments}

We investigate the task relationships discovered by ETT through five research questions:
\begin{itemize}
    \item \textbf{RQ1: Structural Validity.}
    Can ETT recover inter-task relationships from known compositions of reusable motion skills?

    \item \textbf{RQ2: Capability Alignment.}
    Do ETT-derived task families align with independently measured
    multi-policy capabilities?

    \item \textbf{RQ3: Representation Effectiveness.}
    How do different task representations and ETT's design choices
    affect capability alignment?

    \item \textbf{RQ4: Practical Utility.}
    Can the task relationships discovered by ETT guide source-policy selection toward higher transfer success on target tasks?

    \item \textbf{RQ5: Interpretability.}
    Which specific motion-state transitions account for the relationships among tasks, and how do they explain why certain tasks are grouped together?
\end{itemize}
Detailed evaluation protocols and representation controls are provided in the supplementary material.

\subsection{Controlled Validation of Task Structure}
\label{sec:exp-controlled}

\begin{figure}[t]
\centering
\includegraphics[width=\columnwidth]{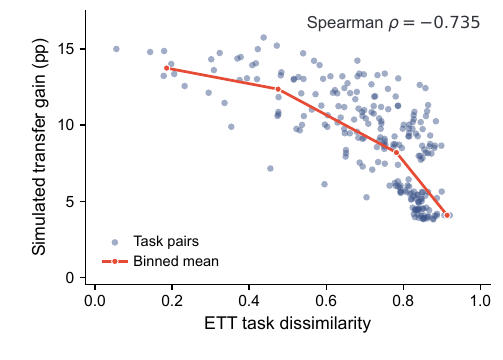}
\caption{ETT distance versus symmetric simulated transfer gain for 231 unordered task pairs. Each pair's gain averages the two directed gains. The orange line shows the mean gain within distance bins.}
\label{fig:controlled-transfer}
\end{figure}

We compose 22 tasks from nine reusable motion skills and collect 50 randomized
demonstrations per task. ETT constructs the topology from motion observations,
while the known skill compositions provide an independent simulated transfer
reference. We compare pairwise ETT distances with symmetric transfer gains
using Spearman's rank correlation $\rho$. For each target, the nearest source
is considered near-optimal if its directed gain reaches at least 95\% of the
best gain among the other 21 candidate sources.

ETT distance strongly correlates with simulated transfer gain
($\rho=-0.735$, Fig.~\ref{fig:controlled-transfer}). Selecting the nearest
source achieves near-optimal gains for 77.3\% of targets, compared with
25.8\% for uniform random selection. These results show that ETT can recover
meaningful task relationships from recurring motion transitions alone,
without access to the underlying skill compositions.

\subsection{Task-Family and Policy-Capability Alignment}
\label{sec:exp-leaderboard}

\begin{figure}[t]
\centering
\includegraphics[width=\columnwidth]{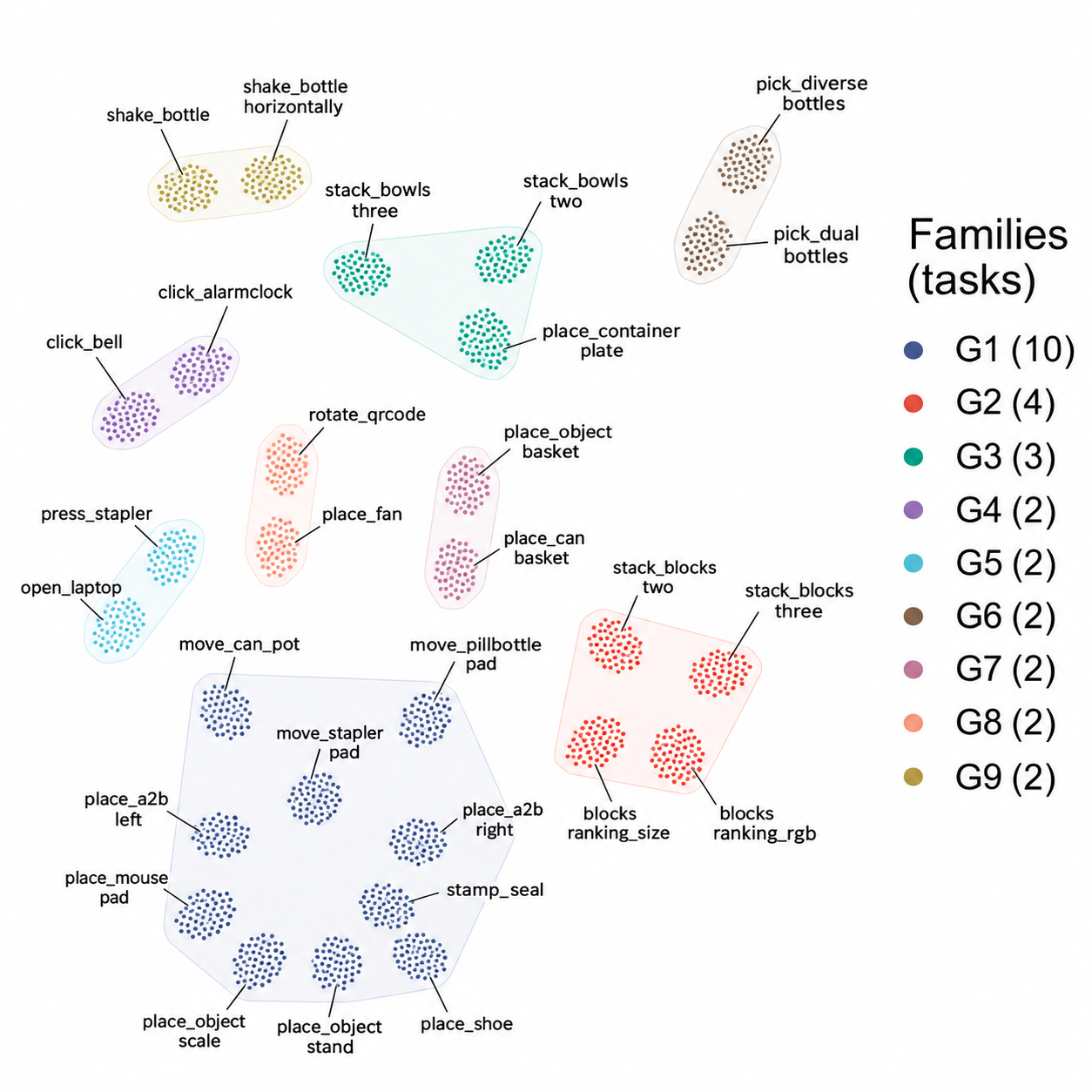}
\caption{ETT-derived families for 29 tasks. Each ellipse represents
one task and contains its 50 demonstrations. Shaded envelopes indicate
family membership. Task anchors are based on ETT dissimilarities with
display adjustments, while episode markers indicate membership rather
than within-task distances.}
\label{fig:ett-task-families}
\end{figure}

\begin{figure*}[!t]
\centering
\includegraphics[width=0.98\textwidth]{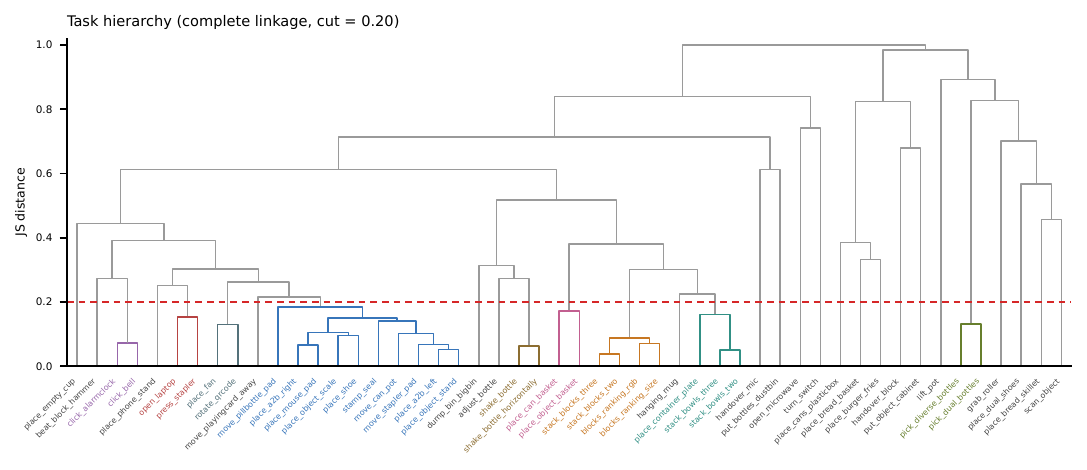}
\caption{Complete-linkage hierarchy of the 50 tasks.
The nine families obtained at a threshold of 0.20 are highlighted.}
\label{fig:task-hierarchy}
\end{figure*}

We construct ETT using 50 demonstrations for each of 50
RoboTwin~\cite{chen2025robotwin} tasks and evaluate whether the
discovered task families correspond to similar policy capabilities.
For each task, an independently measured capability profile records
the success rates of 28 leaderboard policies co-trained on all
50 tasks. We define the capability distance between two tasks as
one minus the Pearson correlation between their profiles.
AUC~\cite{hanley1982auc} measures the probability that a
within-family task pair has a smaller capability distance than a
between-family pair. Ties receive half credit, and an AUC of 0.5
corresponds to chance.

ETT achieves the highest AUC among the evaluated variants in both
settings, reaching 0.868 in clean evaluation and 0.836 under
randomization (Table~\ref{tab:leaderboard}). These scores exceed
the strongest external baselines by 0.081 and 0.095, respectively.

\begin{table}[t]
\centering
\caption{Agreement between ETT-derived task families and independent
multi-policy capability profiles. Coverage counts the tasks assigned
to multi-task families. AUC is reported for clean and randomized
evaluation.}
\label{tab:leaderboard}
\small
\setlength{\tabcolsep}{3pt}
\begin{tabular}{lccc}
\toprule
Variant & Coverage & AUC (clean) & AUC (rand.) \\
\midrule
ETT (full) & 29 & \textbf{0.868} & \textbf{0.836} \\
\midrule
\multicolumn{4}{l}{\emph{Ablations}} \\
Uniform duration & 30 & 0.805 & 0.791 \\
Occupancy only & 31 & 0.767 & 0.734 \\
Euclidean distance & 31 & 0.778 & 0.707 \\
\midrule
\multicolumn{4}{l}{\emph{External baselines}} \\
Proprioception only & 31 & 0.787 & 0.709 \\
Optical flow only & 29 & 0.744 & 0.741 \\
Qwen embedding & 31 & 0.730 & 0.712 \\
\bottomrule
\end{tabular}
\end{table}

\begin{figure}[!t]
\centering
\includegraphics[width=0.95\columnwidth]
{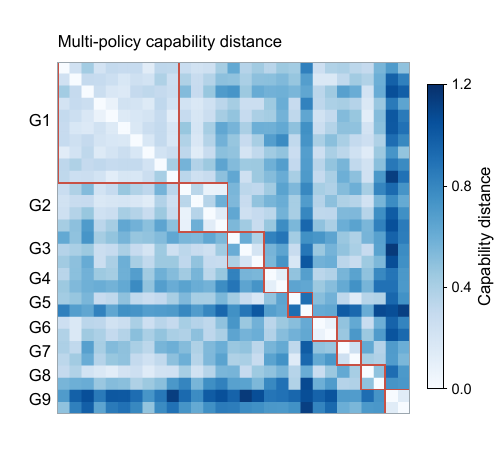}
\caption{Multi-policy capability-distance matrix for the 29 tasks
assigned to ETT families. Tasks are ordered by family. Red boxes
outline the nine families, and lighter cells indicate smaller
capability distances.}
\label{fig:capability-matrix}
\end{figure}

At a clustering threshold of $\theta=0.20$, ETT groups 29 tasks
into nine families, leaving 21 tasks as singletons
(Figs.~\ref{fig:ett-task-families} and~\ref{fig:task-hierarchy}).
For example, block ranking and stacking are assigned to the same
family. ETT also groups bowl stacking with container placement.
Although these tasks have different objectives, they involve
related object-handling motions. The capability-distance matrix
(Fig.~\ref{fig:capability-matrix}) further shows that several
motion-based task families exhibit similar patterns of policy
strengths and weaknesses.

\begin{figure*}[t]
\centering
\includegraphics[width=0.98\textwidth]
{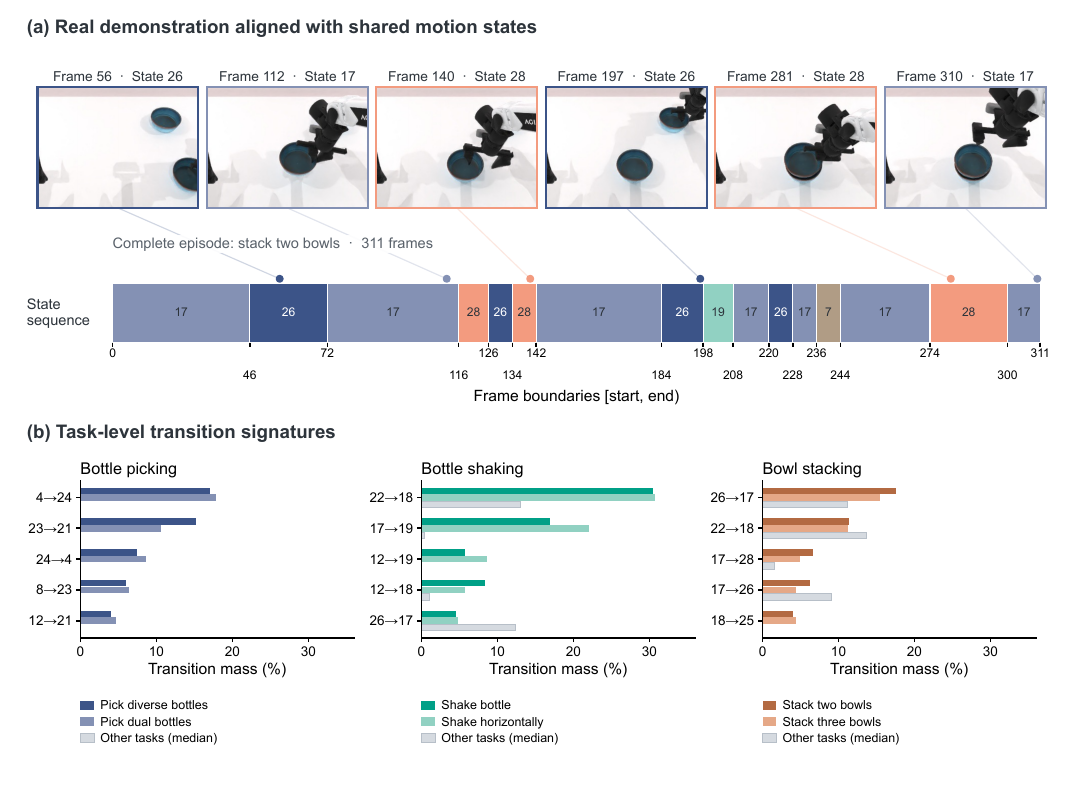}
\caption{Interpreting motion states and task signatures.
(a) Two-bowl stacking frames aligned with the decoded state sequence.
(b) The five highest-mean transitions for each pair of picking,
shaking, and stacking tasks. Bar lengths show shares of total
duration-weighted transition mass. Gray bars show the median
across the other 48 tasks.}
\label{fig:motion-interpretability}
\end{figure*}

\subsection{Task Representation Comparison and Ablation}
\label{sec:exp-representation}

\paragraph{Comparison with Alternative Representations.}
We compare ETT with three alternative task representations:
proprioception-only, optical-flow-only, and Qwen embedding.
Each representation produces its own task partition.
To ensure a comparable evaluation, we consider partitions
covering 29--31 tasks and evaluate them against the same
independently measured capability profiles
(Table~\ref{tab:leaderboard}).

Proprioception captures arm and gripper motion but cannot directly
observe the resulting object motion. Its AUC drops from 0.787
in clean evaluation to 0.709 under randomization. Optical flow
captures visible motion but lacks explicit gripper and
end-effector state, making it difficult to distinguish different
robot operations. Its AUCs are 0.744 and 0.741 in the two
evaluation settings.

The Qwen baseline~\cite{li2026qwen3vlembedding} embeds synchronized
camera frames, instructions, and robot-state traces, then averages
the resulting embeddings into a task prototype. Its AUCs are
0.730 and 0.712. Because the embeddings are pooled into a single
vector, the representation does not explicitly preserve which
motion states follow one another. Scene and instruction
similarity may also influence the resulting task distance.

In contrast, ETT combines robot motion with visual interaction
cues in a shared motion-state space. Its duration-weighted
transition signature captures how local motion states are
organized within each task.

\paragraph{Ablation Study.}
We further examine the contribution of individual ETT components.
Removing duration weighting and assigning equal weight to all
transitions reduces AUC from 0.868 to 0.805 in clean evaluation
and from 0.836 to 0.791 under randomization. Replacing transition
signatures with state occupancy yields AUCs of 0.767 and 0.734.
Replacing Jensen--Shannon divergence with Euclidean distance
gives AUCs of 0.778 and 0.707, respectively.

These results indicate that transition structure, duration
weighting, and distribution-based comparison each contribute
to the alignment between ETT-derived task families and
independent policy capabilities.

\subsection{Structure-Guided Source Selection for Transfer}
\label{sec:exp-transfer}

We train one source policy for each of six RoboTwin tasks, forming three pairs: stacking two or three bowls ($B_2$ and $B_3$), shaking a bottle vertically or horizontally ($S_V$ and $S_H$), and ranking blocks by color or size ($R_C$ and $R_S$).
We evaluate each source policy on the other five tasks without target-task fine-tuning.
ETT uses target demonstrations to select a source policy, but no policy adaptation is performed on the target task.

The within-pair tasks have smaller ETT distances than the cross-pair tasks (0.061 vs.\ 0.374 on average).
Their policies also achieve higher mean directed transfer success (54.2\% vs.\ 14.1\%).
More importantly, selecting the nearest source among the five candidates identifies the best-performing policy for all six targets (Table~\ref{tab:six}).
This selection achieves a mean success rate of 54.2\%, compared with 22.1\% for uniform random selection.
It also matches the oracle performance within this candidate pool.
These results show that ETT can use target demonstrations to identify promising source policies before executing them on the target tasks.

The transfer matrix further reveals differences between task pairs.
The two bottle-shaking policies transfer well in both directions, consistent with their shared motion transitions (Fig.~\ref{fig:motion-interpretability}(b)).
Bowl stacking, however, exhibits a substantial directional gap.
The three-bowl policy achieves 90.0\% success on the two-bowl task, whereas the reverse transfer reaches only 17.5\%.
Although the two tasks share bowl-handling transitions, the three-bowl task requires an additional placement.
This extra step may explain the lower success of transferring from two-bowl to three-bowl stacking.
The result also highlights an important distinction: ETT captures symmetric structural similarity, while actual policy transfer can remain strongly direction-dependent.

\begin{table}[t]
\centering
\caption{Directed zero-shot transfer success (\%) across six tasks. Each source-target pair is evaluated over 40 episodes. Bold entries indicate the source policies selected by ETT. Diagonal entries report source-task performance and are excluded from transfer selection and aggregation.}
\label{tab:six}
\small
\setlength{\tabcolsep}{5pt}
\begin{tabular}{lrrrrrr}
\toprule
Source $\backslash$ Target & $B_2$ & $B_3$ & $S_V$ & $S_H$ & $R_C$ & $R_S$ \\
\midrule
$B_2$ & 82.5 & \textbf{17.5} & 2.5 & 0.0 & 0.0 & 0.0 \\
$B_3$ & \textbf{90.0} & 50.0 & 7.5 & 2.5 & 0.0 & 0.0 \\
$S_V$ & 0.0 & 0.0 & 100.0 & \textbf{100.0} & 0.0 & 0.0 \\
$S_H$ & 0.0 & 0.0 & \textbf{97.5} & 97.5 & 0.0 & 0.0 \\
$R_C$ & 5.0 & 0.0 & 85.0 & 77.5 & 0.0 & \textbf{15.0} \\
$R_S$ & 10.0 & 0.0 & 75.0 & 72.5 & \textbf{5.0} & 27.5 \\
\bottomrule
\end{tabular}
\end{table}

\subsection{Interpretation of Shared Motion Transitions}
\label{sec:exp-interpret}

The task signatures can be linked to specific manipulation events in the demonstrations.
In the two-bowl stacking episode shown in Fig.~\ref{fig:motion-interpretability}(a), the $17\!\rightarrow\!28$ transition occurs twice in the 311-frame trajectory, first during bowl handling and again near final placement.
Across demonstrations, this transition accounts for 6.7\% and 4.9\% of the two-bowl and three-bowl task signatures, respectively, compared with a median of 1.5\% across the other tasks (Fig.~\ref{fig:motion-interpretability}(b)).
This recurring transition provides a concrete explanation for the structural similarity between the two stacking tasks.

The bottle examples further illustrate how ETT distinguishes tasks involving similar objects but different manipulation behaviors.
For the picking pair, three shared transitions, $23\!\rightarrow\!21$, $4\!\rightarrow\!24$, and $24\!\rightarrow\!4$, account for an average of 38.5\% of the signature mass, compared with 0.47\% across the other 48 tasks.
For the shaking pair, the $17\!\rightarrow\!19$ transition accounts for 16.9\% and 22.1\% of the respective task signatures, compared with a median of 0.4\% across the other tasks.
These recurring transitions reveal the motion patterns shared within each task pair while distinguishing bottle picking from bottle shaking.

\section{Conclusion}
\label{sec:conclusion}

We present Embodied Task Topology (ETT), a framework for discovering and organizing relationships among robotic manipulation tasks from multimodal demonstrations.
ETT integrates proprioceptive motion with visual motion captured by a wrist-mounted camera, identifies shared motion states across tasks, and characterizes their temporal organization through duration-weighted state transitions.
These task signatures are compared using Jensen--Shannon divergence to construct a task topology.
Through experiments on controlled skill compositions, multi-policy capabilities, and cross-task policy transfer, we demonstrate that ETT captures meaningful relationships in embodied motion and reveals connections between task structure and policy capabilities.
In zero-shot transfer experiments across six RoboTwin tasks, ETT-based source selection achieves an average success rate of 54.2\%, compared with 22.1\% for uniform random selection.
Further analysis of shared motion-state transitions links these task relationships to concrete manipulation behaviors and their temporal organization.
These findings establish embodied motion structure as a meaningful basis for modeling relationships among robotic tasks, offering a new perspective on organizing embodied experience and facilitating cross-task knowledge reuse.

\section*{LLM Usage Statement}
OpenAI GPT (via Codex) assisted with editing the manuscript and captions,
drafting and revising figure-generation code, and preparing editable
method illustrations. Qwen3-VL-Embedding-2B encoded demonstrations for
the comparison baseline described in the experiments. The authors take
responsibility for the manuscript, figures, and reported results.

{\small
\pretocmd{\bibitem}{\ifnum\value{page}=10\relax\balance\fi}{}{}
\bibliographystyle{ieeenat_fullname}
\bibliography{references}
}

\clearpage
\nobalance
\appendix
\setcounter{equation}{0}
\renewcommand{\theHequation}{supp.\arabic{equation}}
\renewcommand{\theHtable}{supp.\arabic{table}}
\renewcommand{\theHfigure}{supp.\arabic{figure}}
\maketitlesupplementary
\renewcommand{\thesection}{\Alph{section}}
\renewcommand{\thesubsection}{\thesection.\arabic{subsection}}

\renewcommand{\thetable}{S\arabic{table}}
\setcounter{table}{0}
\renewcommand{\thefigure}{S\arabic{figure}}
\setcounter{figure}{0}

\section{Capability Reference}

\subsection{Leaderboard Profiles}
We build the 50-task capability reference from the official RoboTwin 2.0
leaderboard, which reports success rates for 33 models on all 50 tasks
under clean and randomized conditions. These accumulated evaluations
characterize task relationships through shared performance patterns across
models, reducing reliance on the particular results of any single model.
Reusing them also makes use of the substantial computation already invested
in policy training and benchmarking, avoiding the cost of training and
evaluating a new pool of policies.

We keep the 28 models trained on the full 50-task set and form a
model-by-task matrix $X$, with $X_{mi}$ the success rate of model $m$ on task $i$.
Each task is represented by its column profile $x_i\in[0,1]^{28}$. The
capability distance is
\begin{equation}
D^{\mathrm{cap}}_{ij}=1-\operatorname{Pearson}(x_i,x_j),
\end{equation}
clipped to $[0,2]$ with a zero diagonal. This is the same construction as
item-based collaborative filtering: models are raters, tasks are items,
and two tasks are close when the same models succeed on both. It uses no
ETT feature, cluster label, or policy-transfer outcome.
The 50-task profiles therefore measure capability alignment across the full
collection, while the six-task rollout study directly measures source-policy
selection.
\subsection{Family-Level AUC}
Task families provide a natural granularity for source selection in robotic
manipulation. Models can generalize across tasks that share manipulation
structures and capability requirements, even when their objects or goals
differ. Grouping such tasks into families captures the shared capabilities
that make a source useful across related targets. We therefore evaluate
the topology at the family level.

Profiles are evaluated separately
under clean and randomized conditions. Capability distance is defined as
one minus the Pearson correlation between two task profiles. The
family-level AUC measures the probability that a same-family pair has a
smaller capability distance than a different-family pair, with half credit
for ties. The topology is constructed over all 50 tasks. Family-level AUC
is defined on the 29 tasks assigned to non-singleton ETT families; all 50
tasks still participate in topology construction and source ranking. The
same ETT partition is retained for clean and randomized evaluation.

In the main paper, each method's AUC is computed using only the tasks in
its non-singleton families. The appendix also reports an all-50-task view
in Table~\ref{tab:supp-all50-auc}, where every
pair involving a singleton is counted as a different-family pair.

\begin{figure*}[!t]
\centering
\includegraphics[width=\textwidth]{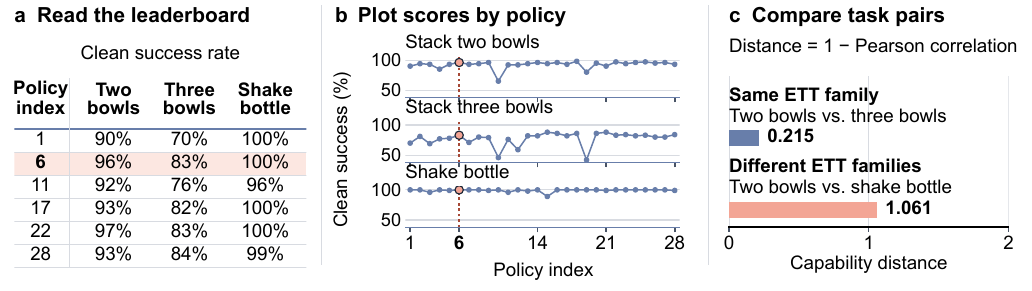}
\caption{From leaderboard scores to family-level AUC.
(a) Clean success rates for six example policies. (b) Each dot is a
policy's score on that task (28 policies total). The highlighted row and
dots mark policy 6. (c) ETT's task partition gives each pair's family
label. AUC compares capability distances between same- and different-family pairs.}
\label{fig:supp-capability-auc}
\end{figure*}

Figure~\ref{fig:supp-capability-auc} illustrates one comparison underlying
the family-level AUC.

\section{Representations and Leaderboard Results}
This section describes the ETT representation, the compared representations,
and the leaderboard-based results. Table~1 of the main paper reports the
aggregate AUCs; the tables below provide the family-level analyses behind
them.

\subsection{ETT Representation}
We construct the RoboTwin task representations from the 50-task dual-arm
manipulation benchmark, using 50 clean demonstrations per
task (2,500 demonstrations in total). Policy-performance measurements are
used only in the subsequent evaluation of the discovered task
relationships; they are not used to construct the motion representations
or task topology.

Each frame is represented by proprioceptive motion and wrist-camera
optical-flow statistics. For each arm, the proprioceptive descriptor
contains the Cartesian end-effector displacement
$(\Delta x,\Delta y,\Delta z)$, the geodesic rotation increment,
gripper opening $o$, and gripper-opening increment
$\Delta o$. The two arms therefore contribute 12 features. Each wrist
camera contributes nine optical-flow statistics: the mean and standard
deviation of flow magnitude, a four-bin magnitude-weighted direction
histogram, the mean flow magnitudes inside and outside a gripper-centered
region, and the ratio of these two regional magnitudes. The two wrists
contribute 18 features, giving a 30-dimensional descriptor per frame. For
frame index $f$, the corresponding optical-flow observation is indexed
by $\lfloor f/2\rfloor$, clamped to the available flow observations.

We fit one diagonal-covariance Gaussian HMM jointly to the demonstrations,
using independent stride-two subsampling within each episode. Feature
standardization is estimated from the sampled observations. Dimensions
with standard deviation at most $10^{-6}$ are removed. Episode boundaries
are retained during fitting, and each full-frame episode is decoded
independently using Viterbi inference, so transitions are
never formed across demonstrations.

Consecutive frames with the same decoded state are grouped into segments.
Short-segment postprocessing uses a minimum length of eight frames: a
short initial or final segment is absorbed into its only neighbor; an
interior short segment is absorbed into its shorter neighbor, with ties
assigned to the preceding neighbor. This procedure is repeated until no
short segments remain. Adjacent segments with the same state label are
then coalesced. Consequently, the resulting duration-weighted transition signatures contain
no self-transitions.

For each transition, the duration of the destination segment is added to
the corresponding state-pair entry. Contributions are pooled across
demonstrations of the same task and normalized globally over all
state-pair entries. The resulting task signature is therefore a
distribution over ordered state transitions, rather than a state-occupancy
histogram. Table~\ref{tab:supp-settings} summarizes the configuration used
for the main ETT topology.

\begin{table}[!htbp]
\centering
\footnotesize
\setlength{\tabcolsep}{3pt}
\caption{Configuration used to construct the RoboTwin task topology.}
\label{tab:supp-settings}
\begin{tabular}{ll}
\toprule
\textbf{Item} & \textbf{Setting} \\
\midrule
Shared states & 32 \\
Covariance & Diagonal \\
Initialization & $k$-means \\
Maximum EM iterations & 25 \\
Convergence tolerance & 0.01 \\
Minimum covariance & $10^{-3}$ \\
Minimum segment length & 8 frames \\
Transition weight & Destination-segment duration \\
Signature normalization & Global over all state pairs \\
Task dissimilarity & Jensen--Shannon divergence$/\log 2$ \\
Hierarchical linkage & Complete \\
Hierarchy cut & 0.20 \\
\bottomrule
\end{tabular}
\end{table}

ETT-derived signature and distance comparisons use a common fitted HMM and
postprocessed segmentation to isolate representation and comparison choices.

Figure~6(a) of the main paper shows a 311-frame demonstration of two-bowl
stacking. Its postprocessed sequence contains 16 segments. Frame intervals
include the start frame and exclude the end frame. For each task
pair in the transition comparison, the five entries with the largest mean
signature mass are reported and compared with the median of the
corresponding entries across the other 48 tasks.

\begin{figure*}[!t]
\centering
\includegraphics[width=\textwidth]{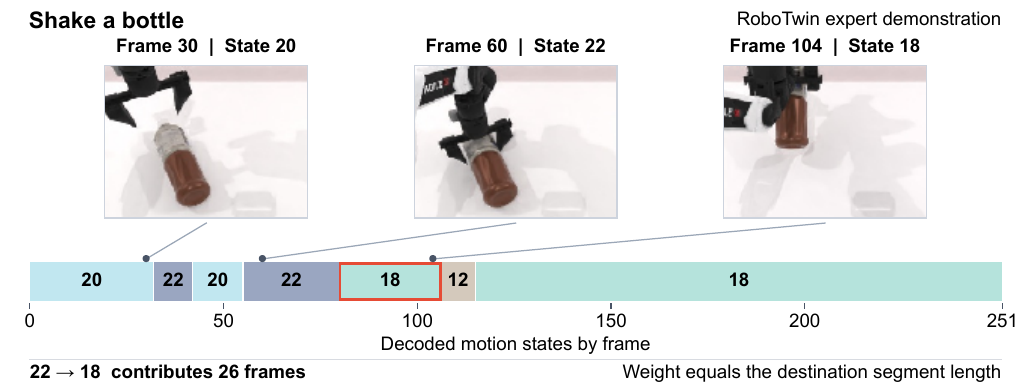}
\caption{From a RoboTwin bottle-shaking demonstration to transition
weights. Three frames are linked to their postprocessed HMM states. The
highlighted transition from state 22 to state 18 contributes 26 frames
to the corresponding state-pair entry before normalization.}
\label{fig:supp-bottle-process}
\end{figure*}

Figure~\ref{fig:supp-bottle-process} illustrates how a decoded demonstration
contributes to the transition signature for bottle shaking.

\begin{table}[!htbp]
\centering
\footnotesize
\setlength{\tabcolsep}{2pt}
\caption{Membership of the nine non-singleton families at a clustering
threshold of $\theta=0.20$.
The remaining 21 tasks are singletons.}
\label{tab:supp-families}
\begin{tabular}{@{}l>{\raggedright\arraybackslash}p{\dimexpr\linewidth-40pt\relax}@{}}
\toprule
Family & Tasks \\
\midrule
G1 (10) & \texttt{move\_can\_pot}, \texttt{move\_pillbottle\_pad},
\texttt{move\_stapler\_pad}, \texttt{place\_a2b\_left},
\texttt{place\_a2b\_right},
\texttt{place\_mouse\_pad}, \texttt{place\_object\_scale},
\texttt{place\_object\_stand}, \texttt{place\_shoe},
\texttt{stamp\_seal} \\
G2 (4) & \texttt{blocks\_ranking\_rgb}, \texttt{blocks\_ranking\_size},
\texttt{stack\_blocks\_three}, \texttt{stack\_blocks\_two} \\
G3 (3) & \texttt{place\_container\_plate}, \texttt{stack\_bowls\_three},
\texttt{stack\_bowls\_two} \\
G4 (2) & \texttt{click\_alarmclock}, \texttt{click\_bell} \\
G5 (2) & \texttt{open\_laptop}, \texttt{press\_stapler} \\
G6 (2) & \texttt{pick\_diverse\_bottles}, \texttt{pick\_dual\_bottles} \\
G7 (2) & \texttt{place\_can\_basket}, \texttt{place\_object\_basket} \\
G8 (2) & \texttt{place\_fan}, \texttt{rotate\_qrcode} \\
G9 (2) & \texttt{shake\_bottle}, \texttt{shake\_bottle\_horizontally} \\
\bottomrule
\end{tabular}
\end{table}
\begin{table*}[!t]
\centering
\footnotesize
\renewcommand{\arraystretch}{0.95}
\setlength{\tabcolsep}{3pt}
\caption{Task-to-family assignment for the four compared representations at
the coverage levels used in Table~1 of the main paper (ETT 29, Qwen 31,
proprioception 31, optical flow 29).
A dash denotes a singleton task.}
\label{tab:supp-assign}
\begin{tabular*}{\textwidth}{@{\extracolsep{\fill}}lcccc@{\hspace{16pt}}lcccc@{}}
\toprule
Task & ETT & Qwen & Prop. & Flow & Task & ETT & Qwen & Prop. & Flow \\
\midrule
\texttt{move\_can\_pot} & G1 & -- & P1 & F1 & \texttt{place\_fan} & G8 & -- & P1 & F3 \\
\texttt{move\_pillbottle\_pad} & G1 & Q1 & P1 & F3 & \texttt{rotate\_qrcode} & G8 & -- & P1 & F3 \\
\texttt{move\_stapler\_pad} & G1 & Q8 & P1 & F1 & \texttt{shake\_bottle} & G9 & Q1 & P3 & F7 \\
\texttt{place\_a2b\_left} & G1 & Q3 & P1 & F1 & \texttt{shake\_bottle\_horizontally} & G9 & Q1 & P3 & F7 \\
\texttt{place\_a2b\_right} & G1 & Q3 & P1 & F1 & \texttt{adjust\_bottle} & -- & Q1 & P3 & -- \\
\texttt{place\_mouse\_pad} & G1 & -- & P1 & F1 & \texttt{beat\_block\_hammer} & -- & -- & P3 & -- \\
\texttt{place\_object\_scale} & G1 & Q3 & P1 & F1 & \texttt{dump\_bin\_bigbin} & -- & -- & -- & -- \\
\texttt{place\_object\_stand} & G1 & Q3 & P1 & F1 & \texttt{grab\_roller} & -- & -- & -- & -- \\
\texttt{place\_shoe} & G1 & -- & P1 & F1 & \texttt{handover\_block} & -- & Q6 & -- & -- \\
\texttt{stamp\_seal} & G1 & Q6 & P1 & F1 & \texttt{handover\_mic} & -- & -- & -- & -- \\
\texttt{blocks\_ranking\_rgb} & G2 & Q2 & P2 & F2 & \texttt{hanging\_mug} & -- & -- & P2 & -- \\
\texttt{blocks\_ranking\_size} & G2 & Q2 & P2 & F2 & \texttt{lift\_pot} & -- & -- & -- & -- \\
\texttt{stack\_blocks\_three} & G2 & Q2 & P2 & F2 & \texttt{move\_playingcard\_away} & -- & Q7 & -- & F1 \\
\texttt{stack\_blocks\_two} & G2 & Q2 & P2 & F2 & \texttt{open\_microwave} & -- & -- & -- & -- \\
\texttt{place\_container\_plate} & G3 & Q11 & P1 & F2 & \texttt{place\_bread\_basket} & -- & Q9 & -- & -- \\
\texttt{stack\_bowls\_three} & G3 & Q12 & P2 & F2 & \texttt{place\_bread\_skillet} & -- & Q9 & -- & -- \\
\texttt{stack\_bowls\_two} & G3 & Q12 & P2 & F2 & \texttt{place\_burger\_fries} & -- & -- & -- & -- \\
\texttt{click\_alarmclock} & G4 & Q5 & P4 & F4 & \texttt{place\_cans\_plasticbox} & -- & Q10 & -- & -- \\
\texttt{click\_bell} & G4 & Q5 & P4 & F4 & \texttt{place\_dual\_shoes} & -- & -- & -- & -- \\
\texttt{open\_laptop} & G5 & -- & -- & -- & \texttt{place\_empty\_cup} & -- & Q11 & -- & F2 \\
\texttt{press\_stapler} & G5 & Q8 & -- & -- & \texttt{place\_phone\_stand} & -- & -- & P1 & -- \\
\texttt{pick\_diverse\_bottles} & G6 & Q4 & P5 & F5 & \texttt{put\_bottles\_dustbin} & -- & Q4 & -- & -- \\
\texttt{pick\_dual\_bottles} & G6 & Q4 & P5 & F5 & \texttt{put\_object\_cabinet} & -- & -- & -- & -- \\
\texttt{place\_can\_basket} & G7 & Q10 & P6 & F6 & \texttt{scan\_object} & -- & -- & -- & -- \\
\texttt{place\_object\_basket} & G7 & Q7 & P6 & F6 & \texttt{turn\_switch} & -- & -- & -- & -- \\
\bottomrule
\end{tabular*}
\end{table*}

\subsection{Compared Representations}
We compare ETT with proprioception-only and optical-flow-only variants and a
joint vision-language embedding.
Each alternative representation produces its own task-distance matrix and
complete-linkage partition. In the main representation comparison, the
resulting partitions cover 29--31 tasks; each AUC is computed using that
representation's own same-family and different-family pairs, and its
partition is held fixed across clean and randomized evaluation.

The Qwen comparison uses one jointly prompted Qwen3-VL-Embedding-2B input
per episode. At each of 32 uniformly sampled time steps, the head and two
wrist views are tiled into a single $960\times256$ frame. The 32 frames are
passed to the model in temporal order as one video. The task instruction
and numerical robot-state trace are serialized into the same prompt. The model returns one 2,048-D embedding per episode.
Episode embeddings are averaged into a task prototype, L2-normalized, and
compared using cosine distance. The resulting distance matrix induces its
own complete-linkage hierarchy. Its partition covers 31 tasks in
non-singleton families and is held fixed across clean and randomized
capability evaluation.

\subsection{Recovered Families}
At a hierarchy cut of 0.20, the 50-task collection yields nine
non-singleton families with sizes 10, 4, 3, 2, 2, 2, 2, 2, and 2,
together with 21 singleton tasks. Table~\ref{tab:supp-families} lists the
membership; the hierarchy figure in the main paper visualizes the same
partition.

\subsection{Family Assignments Across Methods}
Table~\ref{tab:supp-assign} lists, for every task, the family assigned by
ETT, Qwen, proprioception-only, and optical-flow-only at the coverage
reported in Table~1. Family identifiers are local to each method; \texttt{--}
denotes a singleton. ETT produces nine families, Qwen twelve, proprioception
six, and optical flow seven. Table~\ref{tab:supp-failures} summarizes the
main structural deviations.

\begin{table}[!htbp]
\centering
\footnotesize
\renewcommand{\arraystretch}{0.95}
\setlength{\tabcolsep}{2pt}
\caption{Observed deviations of the compared partitions at the
coverage levels used in Table~1 of the main paper.}
\label{tab:supp-failures}
\begin{tabularx}{\linewidth}{@{}lcc>{\raggedright\arraybackslash}X@{}}
\toprule
Method & Cov. & Families & Characteristic deviation \\
\midrule
Qwen & 31 & 12 & Splits placement into four semantic
groups; pairs \texttt{handover\_block}/\texttt{stamp\_seal} and the two
bread tasks by semantic similarity. \\
Proprioception & 31 & 6 & One 14-task group covers placement,
container placement, rotation, and fan; one 7-task group merges block and bowl stacking. \\
Optical flow & 29 & 7 & One 8-task group merges block stacking,
bowl stacking, container placement, and empty-cup placement; one 3-task
group mixes bottle movement, fan, and QR rotation. \\
ETT & 29 & 9 & Keeps placement, block stacking, bowl/container, and
object-specific pairs separate. \\
\bottomrule
\end{tabularx}
\end{table}

The comparison reveals systematic differences. Qwen separates the large
placement family into four semantic groups and pairs tasks such as
\texttt{handover\_block}/\texttt{stamp\_seal} or the two bread tasks by
semantic similarity. Proprioception is coarser: it merges fourteen tasks,
including container placement, rotation, and fan, into one group. Optical flow is closer to
ETT because both are motion-based, but it merges block stacking with bowl
stacking and container placement into one eight-task family. ETT keeps
these groups separate: ten placement tasks, four tasks involving block
ranking or stacking, three bowl/container tasks, and six two-task families. This pattern is
consistent with its higher alignment to the independent capability reference.

Table~\ref{tab:supp-all50-auc} reports the all-50-task family-level AUC
under the same partitions.

\begin{table}[!htbp]
\centering
\small
\caption{All-50-task family-level AUC. Each method uses the partition
shown in Table~S3; all 1,225 task pairs are evaluated, and any pair
involving a singleton is counted as a different-family pair.}
\label{tab:supp-all50-auc}
\begin{tabular}{lcc}
\toprule
Method & Clean & Randomized \\
\midrule
ETT & 0.889 & 0.850 \\
Qwen & 0.725 & 0.752 \\
Proprioception only & 0.795 & 0.755 \\
Optical flow only & 0.780 & 0.793 \\
\bottomrule
\end{tabular}
\end{table}

With singleton-containing pairs included, ETT retains the highest
family-level AUC under both conditions.

\subsection{Hyperparameter Sensitivity}
We vary the HMM state count and the hierarchy cut one at a
time. The tables count non-singleton families and the tasks
they cover. AUC is computed over pairs of covered tasks.

At $\theta=0.20$, $K=32$ gives the highest AUC in both
evaluation settings
(Table~\ref{tab:supp-state-count-sensitivity}).

\begin{table}[!htbp]
\centering
\small
\setlength{\tabcolsep}{3pt}
\caption{State-count sensitivity at $\theta=0.20$.}
\label{tab:supp-state-count-sensitivity}
\begin{tabular}{@{}rccc@{}}
\toprule
$K$ & Families & Coverage & AUC (clean / rand.) \\
\midrule
8 & 9 & 41 & 0.566 / 0.600 \\
16 & 9 & 34 & 0.787 / 0.720 \\
\textbf{32} & \textbf{9} & \textbf{29} & \textbf{0.868 / 0.836} \\
64 & 7 & 22 & 0.837 / 0.816 \\
\bottomrule
\end{tabular}
\end{table}

At $K=32$, the 0.20 cut covers 29 tasks in nine families.
The larger cuts at 0.40 and 0.60 merge families and yield lower AUCs
(Table~\ref{tab:supp-cut-sensitivity}).

\begin{table}[!htbp]
\centering
\small
\setlength{\tabcolsep}{3pt}
\caption{Hierarchy-cut sensitivity at $K=32$.}
\label{tab:supp-cut-sensitivity}
\begin{tabular}{@{}rccc@{}}
\toprule
$\theta$ & Families & Coverage & AUC (clean / rand.) \\
\midrule
0.10 & 7 & 17 & 0.837 / 0.750 \\
\textbf{0.20} & \textbf{9} & \textbf{29} & \textbf{0.868 / 0.836} \\
0.40 & 5 & 38 & 0.678 / 0.653 \\
0.60 & 5 & 42 & 0.593 / 0.572 \\
\bottomrule
\end{tabular}
\end{table}

\section{Controlled Skill-Composition Experiments}
\begin{table}[!t]
\centering
\footnotesize
\renewcommand{\arraystretch}{0.95}
\setlength{\tabcolsep}{2pt}
\caption{Ground-truth skill sequences for the 22 controlled tasks. These
are synthetic compositions over nine skills, not RoboTwin tasks.}
\label{tab:supp-controlled-tasks}
\begin{tabularx}{\linewidth}{@{}l>{\raggedright\arraybackslash}Xc@{}}
\toprule
Task & Ordered skill sequence & \#skills \\
\midrule
carry\_air & reach $\to$ grasp\_air $\to$ carry $\to$ release & 4 \\
carry\_only & reach $\to$ grasp $\to$ carry $\to$ release & 4 \\
carry\_press & reach $\to$ grasp $\to$ carry $\to$ release $\to$ press & 5 \\
carry\_rotate & reach $\to$ grasp $\to$ carry $\to$ rotate $\to$ release & 5 \\
lift\_carry\_rotate & reach $\to$ grasp $\to$ lift $\to$ carry $\to$ rotate $\to$ release & 6 \\
lift\_only & reach $\to$ grasp $\to$ lift $\to$ release & 4 \\
lift\_push & reach $\to$ grasp $\to$ lift $\to$ release $\to$ push & 5 \\
move\_empty & reach $\to$ carry & 2 \\
pick\_place & reach $\to$ grasp $\to$ lift $\to$ carry $\to$ release & 5 \\
press\_only & reach $\to$ press & 2 \\
press\_push & reach $\to$ press $\to$ push & 3 \\
press\_release & reach $\to$ press $\to$ release & 3 \\
press\_twice & reach $\to$ press $\to$ press & 3 \\
push & reach $\to$ push & 2 \\
push\_carry & reach $\to$ push $\to$ grasp $\to$ carry $\to$ release & 5 \\
push\_rotate & reach $\to$ push $\to$ grasp $\to$ rotate $\to$ release & 5 \\
push\_twice & reach $\to$ push $\to$ push & 3 \\
reach\_only & reach & 1 \\
rotate\_only & reach $\to$ grasp $\to$ rotate $\to$ release & 4 \\
rotate\_push & reach $\to$ grasp $\to$ rotate $\to$ release $\to$ push & 5 \\
rotate\_twice & reach $\to$ grasp $\to$ rotate $\to$ rotate $\to$ release & 5 \\
stack\_two & reach $\to$ grasp $\to$ lift $\to$ carry $\to$ release $\to$ reach $\to$ grasp $\to$ lift $\to$ carry $\to$ release & 10 \\
\bottomrule
\end{tabularx}
\end{table}
\subsection{Task Design and Ground Truth}
The controlled collection contains 22 tasks composed from nine reusable
motion skills, with 50 randomized demonstrations per task. The shared HMM
uses 32 diagonal-covariance states and episode-aware stride-two fitting.
Standardization removes constant dimensions, including those associated
with the stationary controlled right arm. The minimum covariance for this
controlled fit is $10^{-2}$. Segment postprocessing and task-signature
construction follow the RoboTwin pipeline described above.

Because skill identities and compositions are known, this benchmark
provides a controlled analytic target: it tests whether ETT recovers the
known composition relations while isolating signature quality from policy
noise and rollout variance.

Table~\ref{tab:supp-controlled-tasks} lists the generation ground truth for
the 22 controlled tasks. These are synthetic skill compositions over the
nine-skill library, not RoboTwin benchmark tasks. \texttt{grasp\_air}
denotes a closed gripper without an object.

\paragraph{Order control.}
\texttt{push\_rotate} and \texttt{rotate\_push} contain the same skills with
the same multiplicities; \texttt{push} occurs before grasping in the former
and after release in the latter. Decoded with the same controlled HMM and
measured by the normalized Jensen--Shannon divergence used in the main
text, ETT gives 0.438 and state occupancy gives 0.039. On this pair, state
transitions provide additional order discrimination beyond state occupancy.

\begin{figure}[!htbp]
\centering
\includegraphics[width=\columnwidth]{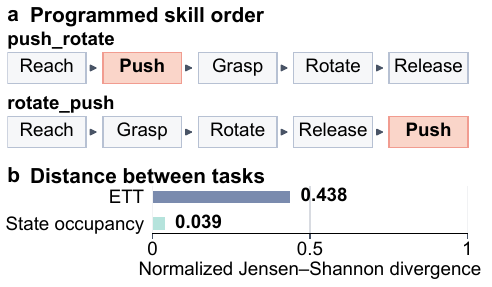}
\caption{Effect of skill order in a controlled task pair. (a) The
programmed sequences differ in where the push occurs. (b) ETT and state
occupancy aggregate the same HMM state sequences over 50 demonstrations
per task. The bars show the normalized Jensen--Shannon divergence
between the tasks for each representation.}
\label{fig:supp-order-control}
\end{figure}

Figure~\ref{fig:supp-order-control} shows the skill sequences and
the resulting distances.

\subsection{Analytic Transfer Reference}
The analytic transfer reference is constructed independently of the
motion representation. We sample 4,000 skill-capability vectors uniformly
from $[0,1]$. Each target task receives a fixed difficulty sampled
uniformly from $[0.3,0.7]$, and its success proxy is a logistic function
with slope 4 applied to the mean capability over its required skills minus
the task difficulty. Simulated source training increases the capability
of each skill present in the source task by 0.2, capped at 1. Skill
identities are used only to construct this reference; they are not used
to fit the motion representation. For a directed source--target pair,
gain is the mean increase in the target success proxy after simulated
source training, evaluated on the same 4,000 initial capability vectors.
For each of the 231 unordered task pairs, the symmetric gain is the mean
of the two directed gains. For
source selection, a selected source is considered near-optimal when its
directed gain is at least 95\% of the best candidate gain among the other
21 tasks. Uniform random selection is evaluated by averaging this
indicator over candidate sources.

The resulting near-optimal selection rates are reported in the main paper.

\begin{figure*}[!t]
\centering
\includegraphics[width=\textwidth]{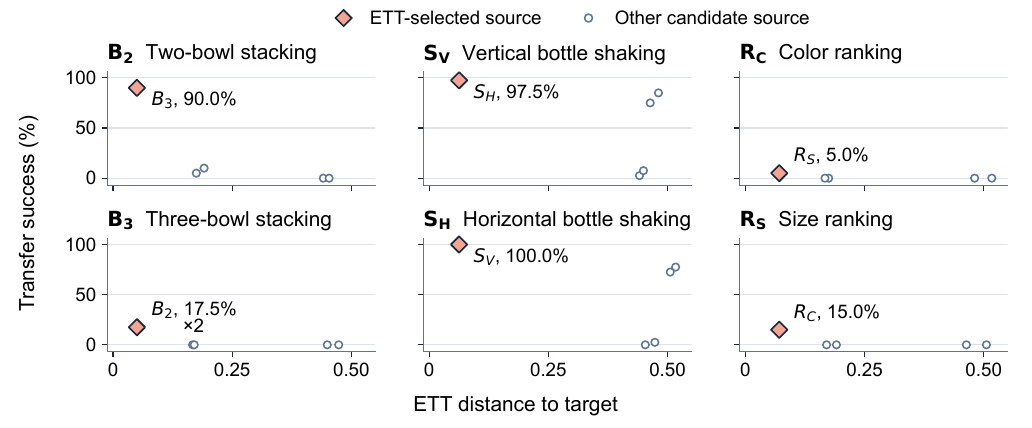}
\caption{Measured transfer success and ETT distance for six RoboTwin
targets. Each panel shows the five non-self source policies for one
target. Diamonds mark the sources selected by ETT. The $\times 2$ mark
indicates two nearly coincident points. Each success rate is measured
over 40 episodes. Task abbreviations follow
Table~\ref{tab:supp-six-tasks}.}
\label{fig:supp-transfer-candidates}
\end{figure*}

\section{Six-Task Transfer Experiments}
\subsection{Pool and Protocol}
\paragraph{Zero-shot policy-transfer evaluation.}
The transfer pool contains six distinct RoboTwin tasks, listed in
Table~\ref{tab:supp-six-tasks}. Each task is treated as an individual source
and target. One source policy is trained for
each task using 50 demonstrations. Each source policy is evaluated on each
target task over 40 simulator episodes. ETT selects, for each target, the nearest
task among the other five candidates using demonstration-derived task
distances. The uniform-random reference averages the measured success
rates of the five candidate sources, while the oracle selects the best
measured source. Diagonal source-target entries are excluded from transfer
selection and aggregation. The shared HMM is fitted once to the 50-task
demonstration collection. Target demonstrations define their task signatures.
At transfer time, ETT executes the retrieved source policy on the target
with its trained weights. Transfer outcomes are used to score the source
choices.

\begin{table}[!htbp]
\centering
\footnotesize
\caption{RoboTwin tasks in the six-task transfer pool.}
\label{tab:supp-six-tasks}
\setlength{\tabcolsep}{2pt}
\begin{tabular}{@{}llp{0.35\linewidth}@{}}
\toprule
Abbrev. & RoboTwin task & Behavior \\
\midrule
$B_2$ & \texttt{stack\_bowls\_two} & Stack two bowls \\
$B_3$ & \texttt{stack\_bowls\_three} & Stack three bowls \\
$S_V$ & \texttt{shake\_bottle} & Shake a bottle vertically \\
$S_H$ & \texttt{shake\_bottle\_horizontally} & Shake a bottle horizontally \\
$R_C$ & \texttt{blocks\_ranking\_rgb} & Rank blocks by color \\
$R_S$ & \texttt{blocks\_ranking\_size} & Rank blocks by size \\
\bottomrule
\end{tabular}
\end{table}

\subsection{Bootstrap Uncertainty}
We estimate episode-level uncertainty by resampling the 40 evaluation
episodes in every directed source--target cell with replacement and
recomputing the ETT-selected-source result, the uniform-random result, and
their paired difference. We use 3,000 bootstrap resamples. These intervals
reflect evaluation-episode variability.
Table~\ref{tab:supp-bootstrap} reports the resulting 95\% intervals.

\begin{table}[!htbp]
\centering
\small
\caption{Episode-level bootstrap for the six-task transfer pool (3,000
resamples; 40 episodes per directed source--target cell).}
\label{tab:supp-bootstrap}
\begin{tabular}{lcc}
\toprule
\textbf{Quantity} & \textbf{Mean (\%)} & \textbf{95\% interval} \\
\midrule
ETT-selected source & 54.2 & [50.8, 57.5] \\
Uniform random source & 22.1 & [20.9, 23.3] \\
Difference & 32.1 & [29.3, 35.0] \\
\bottomrule
\end{tabular}
\end{table}

\newpage
\subsection{Per-Target Source Selection}
\begin{table}[!htbp]
\centering
\small
\caption{Per-target source selection in the six-task transfer pool
(success in percent).}
\label{tab:supp-per-target}
\begin{tabular}{ccccc}
\toprule
\textbf{Target} & \textbf{Source} & \textbf{ETT} & \textbf{Random} & \textbf{Oracle} \\
\midrule
$B_2$ & $B_3$ & 90.0 & 21.0 & 90.0 \\
$B_3$ & $B_2$ & 17.5 & 3.5 & 17.5 \\
$S_V$ & $S_H$ & 97.5 & 53.5 & 97.5 \\
$S_H$ & $S_V$ & 100.0 & 50.5 & 100.0 \\
$R_C$ & $R_S$ & 5.0 & 1.0 & 5.0 \\
$R_S$ & $R_C$ & 15.0 & 3.0 & 15.0 \\
\bottomrule
\end{tabular}
\end{table}
Table~\ref{tab:supp-per-target} provides the target-wise breakdown. Task
abbreviations are defined in Table~\ref{tab:supp-six-tasks}. The random
column averages the other five source policies, and the oracle is the best
measured source for that target. ETT selects
the nearest source without target-specific tuning. These columns evaluate
source selection within the fixed six-policy pool. ETT retrieves the
highest-success source for all six targets, matching the measured oracle
within the candidate pool.
Figure~\ref{fig:supp-transfer-candidates} shows the ETT distances and
measured success rates of all candidate sources for each target.

\end{document}